\documentclass[acmsmall,screen,nonacm]{acmart}
\acmJournal{TOSEM}
\acmYear{2026}
\setcopyright{none}
\usepackage{framed}

\begin{document}

\title{Not All Pixels Cost the Same: Vision Encoder Type Governs the Text-vs-Image Trade-off in Coding Tasks}

\author{Yong Wang}
\email{wangy75@myumanitoba.ca}
\affiliation{%
  \institution{University of Manitoba}
  \country{Canada}
}

\author{Shaowei Wang}
\email{shaowei.wang@umanitoba.ca}
\affiliation{%
  \institution{University of Manitoba}
  \country{Canada}
}

\author{Chengzhou Tang}
\email{chengzhou.tang@umanitoba.ca}
\affiliation{%
  \institution{University of Manitoba}
  \country{Canada}
}

\author{Shaiful Chowdhury}
\email{shaiful.chowdhury@umanitoba.ca}
\affiliation{%
  \institution{University of Manitoba}
  \country{Canada}
}

\begin{abstract}

Large language models are increasingly used for coding tasks such as code completion, summarization, and repository-level question answering, where the relevant context often exceeds a model's input window. Rendering code as an image and feeding it to a vision-language model (VLM) has recently emerged as an alternative to text compression, since some vision encoders can represent text far more cheaply than a tokenizer does. However, vision encoders differ fundamentally in tokenization strategy: \textit{fixed-length} encoders allocate a uniform token budget regardless of image size, whereas \textit{variable-length} encoders scale token counts proportionally with image area. Because VLMs' cost and effectiveness depend heavily on these encoder mechanics, no prior study has systematically contrasted the two types on coding tasks to evaluate their trade-offs. We present a controlled study of image versus text input within the same VLMs, evaluating one fixed-length encoder (Gemma-4 26B-A4B) and one variable-length encoder (Qwen3.8-27B) across four code tasks (single-file completion, cross-file completion, module summarization, and repository-level question answering; 4,526 instances total). We deliver every instance at its natural length rather than a fixed budget and flag instances that overflow the context window. We find that:  \textbf{1. Feasibility} diverges sharply by encoder type: fixed-length encoder consumes only about one-quarter of the tokens for an image compared to text, extending the effective context to approximately 4$\times$ that of text input within the same context window; whereas an image read by a variable-length encoder consumes more tokens than its text counterpart and thus overflows earlier than text. \textbf{2. Effectiveness:} On instances that can be fully fit in the window under both modalities, image input never outperforms text. Image is statistically indistinguishable from text for the variable-length encoder, and statistically significantly worse (by up to 8 points) for the fixed-length encoder. \textbf{3. Cost-effectiveness trade-off:} these two results compound in opposite directions. For the variable-length encoder, image input is strictly dominated — costlier, overflowing earlier, and less effective — so text is the better choice on every axis. For the fixed-length encoder, image input still performs worse than text, but it is the only way to gain extra context and save tokens beyond what text can offer — at the cost of a known, bounded drop in effectiveness. Our results yield encoder-conditioned, actionable guidance: use text by default with a variable-length encoder, and reserve image input for a fixed-length encoder only when context does not fit within the window as text.

\end{abstract}

\maketitle

\section{Introduction}\label{sec:introduction}

Large language models (LLMs) are widely used for coding tasks such as code completion, code summarization~\cite{hou2024llm4se}, and repository-level question answering~\cite{rando2025longcodebench}, and their performance depends heavily on the context information, e.g., other files in the same repository. For real-world coding tasks, the context can be extremely long and exceeds the limits of many LLMs' context window. For example, the median lines of code (LoC) of a module in the Long Code Arena summarization dataset is 1,763, while the median LoC of a LongCodeQA repository is 8,430, well beyond what many LLMs can afford to consume. Consequently, substantial research efforts have been dedicated to compressing the context before it reaches the model, by pruning tokens~\cite{jiang2023llmlingua,jiang2024longllmlingua}, selecting code blocks~\cite{shi2025longcodezip}, or retrieving the relevant snippets~\cite{lewis2020rag}.

Recently, an alternative paradigm has gained attention: render the context as an image and let a vision-language model (VLM) read the image as input. For certain vision encoders, an image of text costs far fewer tokens than the model's own tokenizer needs for the same text.
For example,
DeepSeek-OCR can reconstruct documents with 97\% accuracy at up to a 10$\times$ token reduction~\cite{wei2025deepseekocr},
Glyph reports a 3--4$\times$ compression ratio on long-text benchmarks using a specially trained model~\cite{cheng2025glyph},
and off-the-shelf VLMs can hold 97--99\% accuracy on ``needle-in-a-haystack'' tasks even when decoder tokens are reduced by up to 58\%~\cite{li2025textorpixels}.

For code tasks, Shi et al. evaluate seven multimodal models across four tasks, and the results show that VLMs can effectively read rendered code at a moderate compression ratio and even benefit from syntax highlighting on the image~\cite{shi2026codeocr}.
LongCodeOCR reports that rendering code as an image outperforms text compression tools such as LongCodeZip at an equivalent token budget for tasks such as summarization, completion, and question answering~\cite{zhong2026longcodeocr}.

However, VLMs differ in how their vision encoders turn an image into tokens, and what this difference means for code input has not been studied. The vision encoder architecture decides how many tokens an image costs and the effectiveness of corresponding VLMs. A \emph{fixed-length} encoder resizes every image to a uniform working resolution and spends a fixed token budget on it regardless of its size (e.g., about 256 tokens per image in Gemma-4~\cite{gemmateam2026gemma4}), whereas a \emph{variable-length} encoder keeps the image near its native resolution and emits one token per fixed-size patch (e.g., 32$\times$32 pixels in Qwen3.8~\cite{qwen2025vl,qwen2026qwen38}), so a larger image costs proportionally more tokens (Section~\ref{sec:background-a}). This difference should set the two encoder types apart in feasibility and cost: for a fixed-length encoder, the cost of a page stays flat as the code grows while the text cost grows with every line, so images should fit a longer input into the same context window at a lower token cost; for a variable-length encoder, both costs grow together, so no such gain is expected. How effectiveness relates to this split, i.e., whether the fewer tokens of a fixed-length encoder come at a price in reading accuracy, is unknown. Existing work fixes the compression ratio across models~\cite{shi2026codeocr} or reads the two modalities with different models~\cite{zhong2026longcodeocr}. No prior study has studied the impact of different encoder types. It is therefore interesting to compare the two modalities on the models with different encoders on feasibility, cost, and effectiveness.

In this paper, we explore these questions through a controlled empirical study of image versus text inputs within the same VLMs. We refer to the two ways of delivering the code to a model (as plain text or as rendered images) as the two \emph{input modalities}.
We evaluate two open-weight VLMs with vision encoders consuming tokens for images in opposite ways, where Gemma-4 26B-A4B, whose \emph{fixed-length} encoder outputs approximately 256 tokens per image regardless of its size, and Qwen3.8-27B, whose \emph{variable-length} encoder outputs tokens in proportion to image area.
The evaluation is based on four programming tasks with established benchmarks, comprising a total of 4,526 instances: single-file completion (LCC~\cite{guo2023lcc}), cross-file completion (RepoBench~\cite{liu2024repobench}), module summarization (Long Code Arena~\cite{bogomolov2024longcodearena}), and long-context question answering (LongCodeQA~\cite{rando2025longcodebench}).
Rather than truncating inputs to fit a token budget, we group instances by LoC and deliver the tasks intact to the VLM. An instance whose prompt exceeds the model's context window in a modality is flagged as not delivered in full in that modality, and for every LoC group we report the percentage of instances that each modality delivers in full.

We find that whether a model can still receive the entire input as images depends on how its encoder processes an image. 1) \textbf{Feasibility:} For Gemma-4 26B-A4B with a fixed-length encoder, an image consumes only about one-quarter of the tokens per LoC compared to text, extending the effective context to approximately 4$\times$ that of text input within the same context window, whereas an image read by a variable-length encoder (Qwen3.8-27B) consumes more tokens than its text counterpart and thus overflows earlier than text.
2) \textbf{Effectiveness:} Image input never outperforms text input on instances delivered in full in both modalities. For Gemma-4 26B-A4B with fixed-length encoder, text outperforms image in 7 out of 16 groups (i.e., four tasks $\times$ four LoC groups), by up to 8 points, and shows no significant difference in the other 9 groups, while on Qwen3.8-27B with the variable-length encoder, no significant difference is observed between image and text input.
3) \textbf{Cost-effectiveness trade-off:} For the variable-length encoder (Qwen3.8-27B), text input is the better choice: image input yields no statistically significant improvement in effectiveness, consumes 1.1--1.6$\times$ as many tokens as text, and overflows the context window earlier. For the fixed-length encoder (Gemma-4 26B-A4B), image input is the modality of choice for cost and effective context, requiring only 0.23--0.64$\times$ the tokens of text and providing the only way to exceed the 3,000--4,000 LoC threshold, though it never outperforms text in effectiveness. 4) \textbf{Rendering:} rendering with syntax highlighting, on a dark background, or in a bold font has no statistically significant effect on effectiveness.

We provide actionable takeaways for practitioners and researchers.
\begin{itemize}
    \item \textbf{Yea 1:} If the model uses a variable-length encoder, use text as the first choice.
    \item \textbf{Yea 2:} If the model uses a fixed-length encoder, use image input when the input does not fit within the context window as text, or when saving tokens matters more than a small loss in completion effectiveness; otherwise, use text.
    \item \textbf{Nay 1:} Do not use image input on either type of encoder when effectiveness is the priority and the input fits within the window as text.
    \item  \textbf{Nay 2:} Do not expect the rendering configurations to improve the performance significantly.
\end{itemize}

In summary, the contributions of this paper include:

\begin{itemize}
\item To our knowledge, this is the first study to jointly investigate encoder type and input length as factors governing when image input is a viable substitute for text in code tasks.
\item We provide actionable, encoder-conditioned guidance for practitioners and researchers: when to prefer text, when image input is worth its cost in effectiveness for the context or token savings it buys, and when neither the encoder type nor the rendering configuration can be expected to close the gap.
\item We release a replication package with scripts conducting our experiments and the per-instance outputs of all runs at \url{https://github.com/lopzek/text-vs-image-coding-tasks}.
\end{itemize}

\section{Background and Related Work}\label{sec:background}

In this section, we introduce how VLMs process an image input with their encoders. We then review relevant studies on rendering code as images for coding tasks and alternative text-based solutions.

\subsection{Encoding Images for VLMs}\label{sec:background-a}
VLMs process an image with a vision encoder that transforms pixels into a sequence of visual tokens, which are subsequently consumed by the language model just like text tokens~\cite{liang2026comprehensive}. The number of tokens an image consumes depends on the encoder's architectural design. Fixed-length encoders resize every image to a uniform working resolution, outputting a nearly constant number of tokens regardless of image size or content~\cite{gemmateam2026gemma4} (e.g., approximately 256 tokens per image in Gemma-4). In contrast, variable-length encoders generate one token for each fixed block of pixels~\cite{qwen2025vl,qwen2026qwen38} (e.g., 32$\times$32 pixel blocks in Qwen3.8), so an image twice as large will consume twice as many tokens. We refer to these two different families as \textit{fixed-length} and \textit{variable-length} encoders. Prior work on rendered-text inputs notes that an image is represented either with a fixed amount of visual tokens or with a number proportional to the image resolution~\cite{li2025textorpixels}; the second design is known as dynamic resolution~\cite{qwen2025vl,zhao2025vtcbench}.
These two designs impact cost and performance of a model in completely opposite ways. A fixed-length encoder consumes roughly the same number of tokens for a 10-line page as it does for a 100-line page. Consequently, the token cost per LoC decreases as the page accommodates more code, but the same visual tokens must then describe more lines, resulting in fewer tokens allocated per line. As a contrast, a variable-length encoder keeps the page near its rendered resolution within the encoder's pixel limits, so the tokens available per line do not shrink as a page holds more code, ensuring that the tokens available per LoC do not decrease even as the page contains more code. As a result, its token cost scales with every additional line, potentially even exceeding the cost of the same code in plain-text format. Which trade-off is more advantageous in coding tasks remains an open question: to the best of our knowledge, no prior study has compared these two encoder types in such tasks, and we therefore select one representative of each family (Section~\ref{sec:design-c}). The distinction between the two encoder types forms the cornerstone of our study: it determines not only the token cost of an image, but also exactly how much code the model can receive (Section~\ref{sec:results-a}).

\subsection{Rendering Text as Images for Token Efficiency in VLM}

Saving tokens by rendering text as images (i.e., \emph{optical compression} or \emph{visual-text compression}) was proposed by DeepSeek-OCR, which trained an encoder capable of reconstructing documents from 64--100 visual tokens at about 97\% accuracy under a 10$\times$ compression ratio~\cite{wei2025deepseekocr}. Similarly, Glyph trains a 9B VLM to process rendered long text and reports 3--4$\times$ compression with accuracy comparable to a text-only LLM~\cite{cheng2025glyph}. Li et al. report that off-the-shelf VLMs consume rendered images at about half the tokens on retrieval and summarization tasks~\cite{li2025textorpixels}.

As a follow-up, several studies apply this idea to save tokens on coding tasks. Shi et al.~\cite{shi2026codeocr} vary the compression level applied to a code image and measure how effectiveness degrades as compression increases, while equalizing token budget across the several models they evaluate. This work treats compression ratio as the object of study. In contrast, we treat the vision encoder's token-cost architecture — whether it charges a fixed or size-proportional number of tokens per image — as the object of study, and we deliver code at its natural length rather than a controlled budget, so that feasibility (how far each modality reaches before overflowing) becomes directly observable.
LongCodeOCR renders code into a sequence of compressed images and reports that VLMs reading these images generally outperform text LLMs reading contexts compressed by LongCodeZip across four benchmarks, with the largest gain on summarization and only a small, length-dependent edge on code QA. Its results are binned by input length, but both modalities are compressed to a token budget and read by different models. The authors also point out a fidelity bottleneck on exactness-critical tasks~\cite{zhong2026longcodeocr}. Meanwhile, a skeptical perspective has been gaining popularity. Lee et al. find that a vision encoder is no better than near-zero-parameter baselines at reconstruction, and is only comparable to simple truncation in language modeling~\cite{lee2025badautoencoding}. Similarly, VTCBench finds that the retrieval accuracy of VLMs reading rendered text deteriorates as context length increases, and that their performance collapses on associative-reasoning tasks~\cite{zhao2025vtcbench}. LensVLM reports that naive visual reading of compressed code falls far below the text upper bound, and that even a learned tool that expands compressed images back to their source text recovers only part of the gap~\cite{xie2026lensvlm}. Unlike these studies, which typically compare rendered images against compressed or truncated text under a fixed token budget, and often run tests across different models, we compare image and text inputs on the same model, without truncating or modifying the input code, using matched prompts for both input modalities.

\subsection{Managing Long Code Context as Text}\label{sec:background-b}
The widely used text-based alternatives to image compression are text compression and retrieval. For example, token-pruning methods discard tokens that a smaller model deems predictable~\cite{jiang2023llmlingua,jiang2024longllmlingua}. LongCodeZip adapts the idea to code by ranking and selecting code blocks under a token budget, reaching up to a 5.6$\times$ compression ratio on completion, summarization, and repository QA~\cite{shi2025longcodezip}. Retrieval-augmented generation (RAG) fetches only the relevant parts~\cite{lewis2020rag,he-etal-2026-codepromptzip}.
However, all these methods predetermine what the model can and cannot see as input, and even when the entire context fits, models attend poorly to information in the middle~\cite{liu2024lostmiddle}. Existing surveys and empirical comparisons of prompt compression~\cite{li2025promptsurvey,zhang2025empirical} evaluate such methods at fixed compression ratios, which is the methodology the image-versus-text studies above inherited. In contrast, our study applies zero compression on the input side: the analytical axis is the natural LoC of the input content, and the core question is which modality should be used for the complete input.

\section{Experimental Design}\label{sec:design}

In this section, we present our research questions (RQs), four coding tasks and corresponding datasets, two VLMs, two input modalities and their prompts, the experiment setup for delivering each instance under natural LoC, our specific implementation details, and the analysis methodology for each RQ.

\subsection{Research Questions}\label{sec:design-a}

Our study answers four RQs:

\begin{itemize}
\item \textbf{RQ1 (Feasibility):} How does the feasibility of delivering the full input as image vs. text vary across encoder type and input size?
\item \textbf{RQ2 (Effectiveness):} How does the effectiveness of image vs. text input differ across encoder type and input size?
\item \textbf{RQ3 (Cost-effectiveness):} How cost-effective is image input relative to text input across encoder type and input size?
\item \textbf{RQ4 (Rendering):} Does rendering configuration affect the effectiveness of image input?
\end{itemize}

In RQ1, for each task, model, and LoC group, we measure feasibility: up to what LoC each input modality still delivers the whole input, since an input modality that fails to deliver the input in full has no comparable effectiveness. Because the fixed-length and variable-length encoders differ in how many tokens they charge per image, we expect this feasibility boundary to diverge between the two models. RQ2 then measures the effectiveness gap between the two input modalities, testing whether the paired difference is statistically significant and reporting its effect size, again separately for each encoder type. RQ3 turns to another factor that practitioners care about, namely input tokens per instance; combined with the feasibility and effectiveness results from RQ1 and RQ2, this offers a cost–effectiveness perspective showing where switching to images is both reasonable and effective for each encoder type. Finally, RQ4 examines the impact of rendering (i.e., the color theme, syntax highlighting, and font weight), since a screenshot carries the editor's theme and layout rather than plain text.

\subsection{Tasks, Datasets, and Metrics}\label{sec:design-b}

We study four common programming tasks, spanning from character-level code prediction to repository-level code understanding, each drawing on a different scale of context, and each with established benchmarks. The details are presented in Table~\ref{tab:tasks}.

\begin{table}
\caption{The four tasks. Instances are the whole benchmark for the two smaller datasets and a stratified sample for the two larger ones; LoC groups are measured on the code the model must read.}
\label{tab:tasks}
\small
\setlength{\tabcolsep}{4pt}
\begin{tabular}{@{}p{0.15\textwidth}p{0.18\textwidth}p{0.1\textwidth}p{0.27\textwidth}p{0.12\textwidth}p{0.07\textwidth}@{}}
\toprule
\textbf{Task} & \textbf{Benchmark} & \textbf{Instances} & \textbf{LoC groups and N} & \textbf{Metric} & \textbf{Max output} \\
\midrule
Single-file completion & LCC (Python)~\cite{guo2023lcc} & 1,867 of 10,000 & $<$500 (1,000), \mbox{500--1K} (500), \mbox{1--2K} (308), \mbox{2--4K} (58), \mbox{4--8K} (1) & edit similarity (ES), 0--100 & 128 tokens \\
\hline
Cross-file completion & RepoBench-C v1.1 (Python, cross-file-first)~\cite{liu2024repobench} & 2,000 of 8,033 & $<$500 (500), \mbox{500--1K} (500), \mbox{1--2K} (500), \mbox{2--4K} (432), \mbox{4--8K} (58), 8K+ (10) & ES, 0--100 & 128 tokens \\
\hline
Module summarization & Long Code Arena module summarization~\cite{bogomolov2024longcodearena} & 216 (all) & $<$500 (39), \mbox{500--1K} (37), \mbox{1--2K} (36), \mbox{2--4K} (38), \mbox{4--8K} (19), 8K+ (47) & BERTScore F1, 0--100 & 128 tokens \\
\hline
Long-context question answering (QA) & LongCodeQA~\cite{rando2025longcodebench} & 443 (all) & $<$500 (1), \mbox{500--1K} (1), \mbox{1--2K} (36), \mbox{2--4K} (83), \mbox{4--8K} (98), 8K+ (224) & accuracy, \% & 2,048 tokens \\
\bottomrule
\end{tabular}
\end{table}

\textbf{Single-file completion} requires the model to predict the next line of an incomplete block of code given the rest of the code. We split each LCC file at the last function or class definition. The incomplete function is always given to the model as text, and everything above is the context. We deliver the context in both input modalities (i.e., as text and as images). Following the benchmark requirements, we retained files where the incomplete function contains at most 50 LoC.

\textbf{Cross-file completion} requires predicting the next line of code given the file's own prefix and cross-file snippets retrieved by RepoBench from the repository. In this benchmark, the snippets are the context and the prefix is shown as text. Both completion tasks (single-file and cross-file) are scored using edit similarity (ES; a Levenshtein-based similarity on a 0--100 scale)~\cite{guo2023lcc,liu2024repobench}.

\textbf{Module summarization} requires providing documentation given the module code, and is scored by calculating the BERTScore F1~\cite{zhang2020bertscore} against the reference documentation.

\textbf{Long-context QA} presents a four-option multiple-choice question about the entire code repository and is scored based on accuracy~\cite{rando2025longcodebench}.

Lines of code is the long-standing software size measure~\cite{park1992sizemeasurement}, grouping programs by their size in LoC is routine practice~\cite{alpernas2020wizardloc}, and recent studies of code LLMs adopt LoC as their length axis~\cite{wang2025codegenerrors}. To understand the impact of input size, instead of truncating every instance down to a fixed token budget, we group instances by their own LoC (physical lines of the delivered code, including blank and comment lines) and deliver the entire code to the model. We first counted the LoC for every instance across the four datasets by conducting a full census of all 10,000 LCC instances, 8,033 RepoBench Python instances, and all 216 and 443 instances from the other two datasets. We chose four LoC groups per task and sampled up to 500 instances (fewer if a group had less data available) per group with a fixed seed. The two smaller datasets are used in full without sampling.
Table~\ref{tab:tasks} outlines the six shared LoC groups and instance counts, and all subsequent evaluations are calculated within these groups.
Note that the group sizes differ across tasks because the tasks' natural LoC diverges by more than an order of magnitude (e.g., the median for LCC files is 279 LoC, whereas the median for LongCodeQA repositories is 8,430 LoC).

\subsection{Studied Models}\label{sec:design-c}

We study two open-weight VLMs chosen to represent the two opposite ways in which encoders process an image (Table~\ref{tab:models}). We select one representative of each encoder family, and both are the most recent open-weight releases of their product lines that fit four 24 GB GPUs. \textbf{Gemma-4 26B-A4B}~\cite{gemmateam2026gemma4} is a mixture-of-experts (MoE) model (26B parameters in total, about 4B active) that employs a \emph{fixed-length} vision encoder which turns every image into about 256 tokens regardless of its resolution (244--280 in practice; its processor caps the count at 280). \textbf{Qwen3.8-27B}~\cite{qwen2026qwen38}, in contrast, is a dense 27B model whose encoder emits one token per 32$\times$32-pixel block, so its token consumption scales proportionally with the image's pixel area. We call it a \emph{variable-length} encoder. Both models accept 262,144 positions by architecture. We deploy both with the same 32K-token window (Section~\ref{sec:design-d}).
Note that this is merely the operational context window of our hardware (Section~\ref{sec:design-f}) rather than an architectural limitation of the models. We keep the windows identical for both input modalities, and consistently evaluate feasibility against the context window of the exact same model.

\begin{table}
\caption{The two models and how many visual tokens they produce per image. The page layout (page size and font size) is the one calibrated in Section~\ref{sec:design-d} and reported in Section~\ref{sec:discussion-c}; the last column is the resulting image cost per LoC.}
\label{tab:models}
\small
\setlength{\tabcolsep}{4pt}
\begin{tabular}{@{}p{0.14\textwidth}p{0.12\textwidth}p{0.11\textwidth}p{0.26\textwidth}p{0.16\textwidth}p{0.1\textwidth}@{}}
\toprule
\textbf{Model} & \textbf{Architecture} & \textbf{Vision encoder} & \textbf{Visual tokens per image} & \textbf{Page layout used (px)} & \textbf{Visual tokens per LoC} \\
\midrule
Gemma-4 26B-A4B & MoE, $\sim$4B active & fixed-length & about 256 (244--280 as served) & 1120$\times$2240, 16 px font & 2.3 \\
\hline
Qwen3.8-27B & dense & variable-length & one per 32$\times$32-pixel block after resizing (patch 16 with 2$\times$2 merge; 672 at our page size) & 896$\times$784, 16 px font & 13.6 \\
\bottomrule
\end{tabular}
\end{table}

\subsection{The Two Input Modalities and Their Prompts}\label{sec:design-d}

All comparisons are conducted ``within the same model'': under identical hardware and software environments with greedy decoding, the same model receives the same code either as plain text (the \textbf{text input}) or as rendered images (the \textbf{image input}). For a given task, the two prompts share the same task instruction and output constraints, and differ only in the wording that points the model to the code. For example, the single-file completion instruction for the text input reads: ``Below is Python source code that provides context, followed by an incomplete function from the same file. Output ONLY the next line of code that continues the function. \ldots{}'', whereas for the image input, it reads: ``The image(s) above show Python source code that provides context. Below is an incomplete function from the same file. \ldots{}'', with the same output constraints. The QA prompts utilize the instructions from the benchmark itself, and only expand the word ``repository'' to ``repository as image(s)''. The code portion of each prompt follows the benchmark's official prompt format~\cite{guo2023lcc,liu2024repobench,bogomolov2024longcodearena,rando2025longcodebench}; the instruction sentences are ours and differ between the two modalities only in the words that point to the code. All templates are included in the replication package.

\textbf{Rendering.} For the image input, we render the context as images of monospaced black code on a white background, with no syntax highlighting, line numbers, or other decoration (the \textbf{plain rendering}), and split it at line boundaries into as many pages as the code needs; each page is delivered to the model as one image.

\textbf{Character height.} All pages are rendered at a 16 px font for both models (Table~\ref{tab:models}) (this is the font size of the rendering; the character height the encoder actually sees, after its own resizing of the page, is 7.9 px on Gemma-4 and 15.7 px on Qwen3.8 at the 5th percentile, Section~\ref{sec:discussion-c}). Character height and compression rate are directly linked: a smaller character height packs more lines of code into the same image resolution, so for a fixed-length encoder, which spends a constant token budget per image regardless of content, a smaller character height yields a higher effective compression rate (fewer tokens per LoC). Before the study, we therefore calibrated this choice empirically rather than fixing it arbitrarily. We rendered a series of decreasing character heights (from 20 px down to 2 px) on 50 real code pages and located the height below which each model's transcription accuracy starts to fall. We then chose a height comfortably above this falling point for both models. In other words, our setting corresponds to a reasonable compression rate each model can sustain before its reading accuracy degrades. More details can be found in Section~\ref{sec:discussion-c}.

\textbf{No content is silently lost.} We set an input limit on the whole prompt of every instance (instructions, code, and question, counted as served tokens as in Section~\ref{sec:design-g}): 32,640 tokens for completion and summarization, and 30,720 tokens for QA; the maximum output length of each task is listed in Table~\ref{tab:tasks}. An output that reaches its maximum length is truncated, and the number of generated tokens and whether the limit was reached are recorded for every instance (Section~\ref{sec:discussion-b}). If the prompt exceeds the input limit in a modality, the instance is flagged as \textbf{not delivered in full} in that modality.

\subsection{Implementation Details}\label{sec:design-f}

We run all experiments on a server with four NVIDIA GeForce RTX 3090 GPUs (24 GB VRAM each), an AMD Ryzen Threadripper 3960X CPU, and 251 GB of RAM, utilizing a pre-release version of vLLM 0.22.1, transformers 5.10.1, and PyTorch 2.11 (CUDA 12.9). Each instance was run four times (i.e., 2 modalities $\times$ 2 models).
Each configuration was run once, and greedy search with temperature 0 was used.

\subsection{Approach to the RQs}\label{sec:design-g}

\textbf{RQ1.} For each task, model, and LoC group, we measure feasibility using \textbf{full-delivery rate}, which is the proportion of instances in a group that it delivers in full. We call the input length up to which a modality's full-delivery rate stays at or above one half its \textbf{effective context}, and measure the full-delivery rate across LoC groups to compare the effective context of the two modalities.

\textbf{RQ2.}
To compare the effectiveness between image and text, we then calculate their paired difference on the instances delivered in full in both modalities, and test it with a two-sided Wilcoxon signed-rank test~\cite{wilcoxon1945ranking} (excluding zero differences) with Holm adjustment within each task family across different LoC groups. For every group we report the mean difference with its 95\% bootstrap interval and Cliff's $\delta$ as the effect size, with the thresholds ($|\delta|$ $<$ 0.147 negligible, $<$ 0.33 small, $<$ 0.474 medium, otherwise large)~\cite{romano2006cliffsdelta}.
Note that for pair-wise comparison, we only collect the pairs where both modalities can be delivered in full. We report the mean over bootstrap sampling, where we sample 100,000 with replacement. We also flag any group with fewer than 30 pairs of instances as not robust and report it descriptively. A group with no instance delivered in full in both modalities at once (i.e., with no pair) is labeled \textbf{not testable}.

\textbf{RQ3.} Cost refers to the number of input tokens read by the model (i.e., everything within the prompt: instructions, code, and questions) for an instance using a model.
Text tokens are generated by the model's own tokenizer (averaging approximately 9--11 tokens per LoC on our data), whereas visual tokens are generated by the two different encoders: about 256 visual tokens per image on Gemma-4 regardless of its size (244--280 as measured) and one per 32$\times$32-pixel block of the resized image on Qwen3.8, which translates to 2.3 and 13.6 visual tokens per LoC, respectively (Table~\ref{tab:models}). \textit{Note that in the same VLM, the visual token and text token are equivalent after encoding, so the two token counts are directly comparable as a measure of context budget.} For analysis, we used the same paired Wilcoxon test to evaluate the per-instance token differences across different modalities with Holm adjustment across all groups. To understand the cost-effectiveness trade-off between image and text input across encoder type and input size, we plot a ``cost--effectiveness'' view, which presents the cost ratio of each group against its corresponding effectiveness difference. The ``cheaper and not significantly worse'' region represents exactly where employing images as input yields a return in practice.

\begin{figure}
\centering
\includegraphics[width=\textwidth]{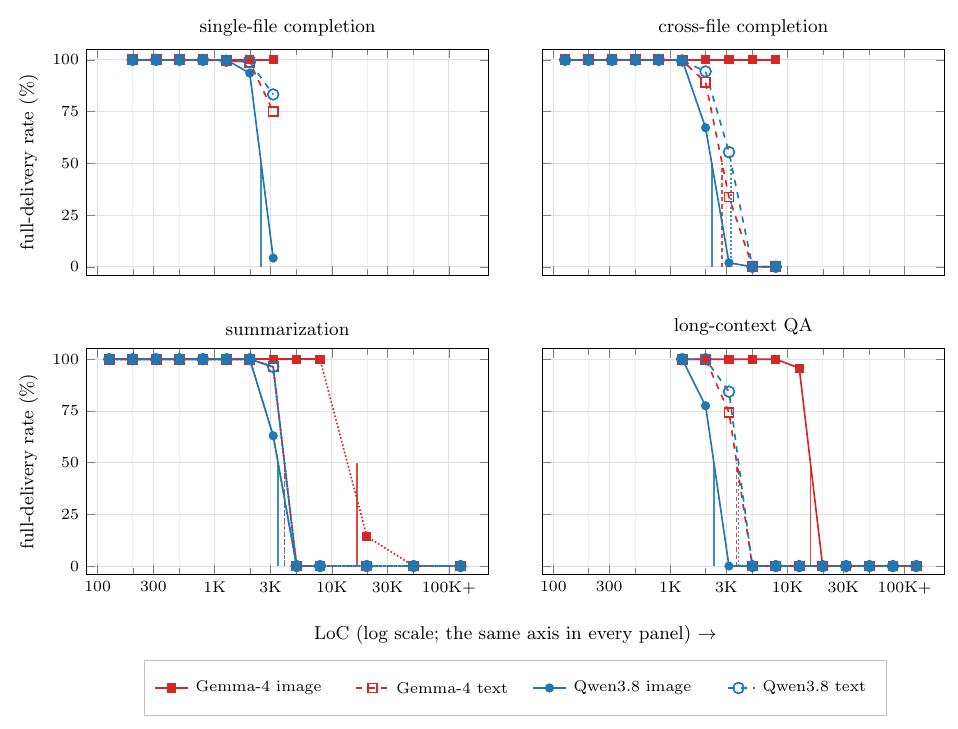}
\caption{The full-delivery rate against LoC, on one logarithmic scale shared by the four panels (instances grouped five per factor of ten; inputs shorter than 100 LoC fall into the first group, and the rightmost point of the summarization and QA panels is the group of 100K LoC and more). Groups with fewer than five instances are not drawn; a dotted segment bridges them. Solid lines are the image input, dashed the text input; red is Gemma-4, blue is Qwen3.8. The thin vertical lines mark where each curve falls to one half (interpolated between neighboring groups). The text input on both models and Qwen3.8's images share the same 32K-token window and fall to one half at about 2,000--4,000 LoC; Gemma-4's image input holds out to about 16,000 LoC.}
\Description{The full-delivery rate against LoC, on one logarithmic scale shared by the four panels (instances grouped five per factor of ten; inputs shorter than 100 LoC fall into the first group, and the rightmost point of the summarization and QA panels is the group of 100K LoC and more).}
\label{fig:feasibility}
\end{figure}

\textbf{RQ4.} To understand the rendering impact, we randomly sample 500 instances below 1,000 LoC (325 from $<$ 500 and 175 from 500–1K) from the single-file completion dataset. We use single-file completion because the next-line prediction depends on reading individual characters for this task, and the input is below 1,000 LoC so that both models deliver every sampled instance in full in both modalities (Fig.~\ref{fig:feasibility}). We explore four variants related to color theme, syntax highlighting, and font weight that simulate the environment used by developers in IDE: (a) syntax highlighting on the light background (the VS Code \emph{Default Light} palette, applied with Pygments); (b) a dark background without highlighting; (c) syntax highlighting on the dark background (the VS Code \emph{Dark+} palette); and (d) a bold font. All four variants keep the page layout of the plain rendering, so the image input costs the same number (to within 12 per instance) of tokens under every variant. All four variants form paired contrasts against the plain rendering, and the text input of the same instances is taken from the main runs. Same as RQ2, we use bootstrap sampling and report mean. We also compare the variants using Wilcoxon signed-rank test with Holm adjustment across the four contrasts of each model.

\section{Results}\label{sec:results}

\subsection{RQ1 (Feasibility): How does the feasibility of delivering the full input as image vs. text vary across encoder type and input size?}\label{sec:results-a}

Fig.~\ref{fig:feasibility} shows the full-delivery rate of each modality against LoC, using the same LoC scale for all four tasks. As shown, the two models exhibit completely opposing behaviors when compared to their own text inputs, and the direction depends heavily on the encoder type. Gemma-4's fixed-length encoder possesses an effective context that far exceeds its own text input. When read as text, inputs begin to exceed the 32K-token window at around 1,300 LoC, and the vast majority fail to fit by roughly 3,000--4,000 LoC (specifically, depending on the code density of the instance, the full-delivery rate for text inputs drops to 50\% between 2,800 and 3,900 LoC).
In contrast, when reading code as images, Gemma-4 successfully receives every input fully up to approximately 12,000 LoC, and still receives half of them in full at around 16,000 LoC. This is roughly 4$\times$ further than the text input, and the image input delivers 100\% of the instances in 21 of its 23 groups. We quantify the token-cost difference behind this gain in RQ3.
The image input moves the boundary from about 3,000--4,000 LoC to about 16,000 (though a wider context window would scale both upper bounds proportionally).
Qwen3.8's variable-length encoder behaves entirely differently. In the code completion task, its image inputs begin to lose instances due to overflow at around 2,000 LoC, and drops to half near 2,300--2,500 LoC. This drop occurs even before that of its own text inputs, which do not fall to half before about 3,300 LoC. Notably, it can fully receive only 16\% of instances for cross-file 2--4K LoC, and only 5\% of instances for QA 2--4K LoC, completely failing to receive any beyond these points, whereas text delivers 69\% and 87\%, respectively. Consequently, whether rendering code as images can extend a model's effective context is determined not by properties of the image input itself, but by how the number of visual tokens the encoder produces scales with the image — a token-cost mechanism we quantify directly in RQ3.

\begin{framed}
\noindent\textbf{Finding 1:} Whether a model can still receive the entire input as images is decided by its encoder type: images read by a fixed-length encoder consume only about one-quarter of the tokens per LoC compared to text, extending the effective context to approximately 4$\times$ that of text input within the same context window, whereas images read by a variable-length encoder consume more tokens and overflow earlier than text.
\end{framed}

\begin{figure}
\centering
\includegraphics[width=\textwidth]{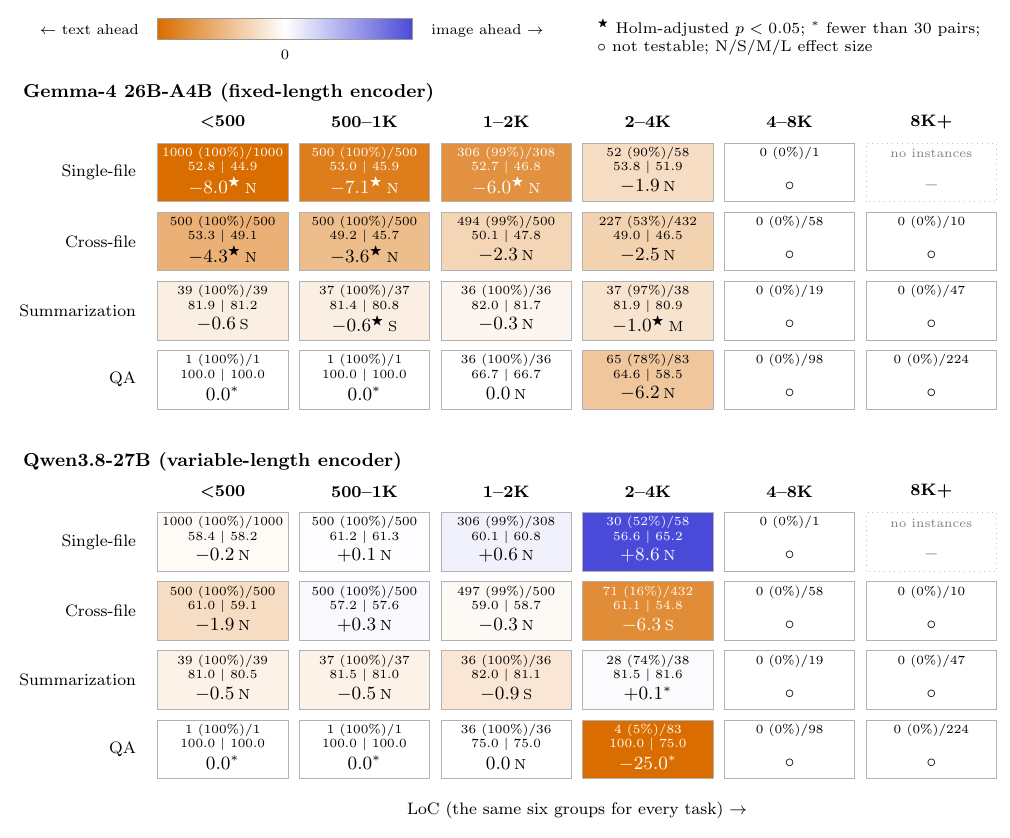}
\caption{The complete-input map on one LoC scale shared by the four tasks (top: Gemma-4, fixed-length encoder; bottom: Qwen3.8, variable-length encoder). Each square gives the instances delivered in full in both modalities, followed by their share in parentheses, over the instances of that LoC group, the mean score of the text input and of the image input on those instances (text $|$ image), and their paired difference image $-$ text; color depth is that difference in points, on one scale per task row. A dotted square means no instances in that group. The number of instances which can be delivered in both modalities and its full-delivery rate for each group is presented on top of each cell. A star marks a statistically significant difference (two-sided Wilcoxon signed-rank test, Holm-adjusted p $<$ 0.05 within each task family). An asterisk indicates a group with fewer than 30 pairs (reported descriptively), and a circle indicates a group that is not testable. The letter beside a tested difference is its effect size by Cliff's $\delta$ (N: negligible, S: small, M: medium, L: large).}
\Description{The complete-input map on one LoC scale shared by the four tasks (top: Gemma-4, fixed-length encoder; bottom: Qwen3.8, variable-length encoder).}
\label{fig:map}
\end{figure}

\subsection{RQ2 (Effectiveness): How does the effectiveness of image vs. text input differ across encoder type and input size?}\label{sec:results-b}

Fig.~\ref{fig:map} shows the comparison between text and image inputs across four tasks on the shared LoC scale. We report that in none of the 32 groups with at least one instance delivered in full in both modalities is image input statistically significantly better than text input, nor does the interval of the paired difference lean toward the image side.
On the shared scale of Fig.~\ref{fig:map}, the only cell leaning toward images is Qwen3.8's single-file 2--4K group, however the difference is not significant (+8.6 points on 30 pairs, Holm-adjusted p = 1.0).

The extent to which image input falls behind text input depends on the specific model.
On Gemma-4 (fixed-length encoder), image input performs worse than text in every completion group, with gaps ranging from 1.9 to 8.0 ES points on single-file completion and from 2.3 to 4.3 points on cross-file completion.
Specifically, below 500 LoC the gap is $-$8.0 points (52.8 vs. 44.9; Holm-adjusted p $<$ 0.001, Cliff's $\delta$ = $-$0.117). Among the 16 Gemma-4 groups with pairs (four tasks $\times$ four LoC groups), the difference is statistically significant in 7 (five completion and two summarization groups).
On the other hand, on Qwen3.8 with its variable-length encoder, no significant difference is observed in any of the 16 groups with pairs.

One possible explanation is that the image resolution allocated per LoC is too low on the fixed-length encoder.
For example, for the model Gemma-4, an image costs about 256 tokens, regardless of whether it contains 10 or 100 lines of code, and this comes to 2.3 tokens per LoC at the image resolution that it can read, whereas Qwen3.8 reserves 13.6 tokens per line of code.
Next-line prediction tasks require character-level accuracy for reading identifiers and indentation, a critical capability that a token budget fixed at a low number per image strips away when the image contains many lines. Note that the explanation is about the tokens available per LoC, not legibility: Gemma-4's transcription accuracy remains flat down to 5 px, well below the 7.9 px (5th percentile) at which its images are served (Section~\ref{sec:discussion-c}).

The two modalities also differ in how they follow the answer-format instruction on QA tests: Qwen3.8's text input always answers with a bare letter (2 generated tokens on average), whereas its image input does so in 52--66\% of the instances, and in the remaining cases, it generates prose-like long answers (averaging 853--1,099 tokens, which raises the mean over all image-input instances to 290--444 tokens) and scores 18--31 points lower on those long answers. On Gemma-4 the pattern is reversed (image input responds with bare letters in 94--100\% of the instances, compared to 25--79\% for text input). Part of every QA gap is therefore instruction following rather than code reading. In summary, once a task is about gist or structure rather than exact characters, the two modalities differ by under one point on summarization and are largely not testable on QA, partly because these benchmarks exhibit low sensitivity in distinguishing between any two forms of input.

\begin{framed}
\noindent\textbf{Finding 2:} Image input never outperforms text input on instances delivered in full in both modalities. For Gemma-4 26B-A4B with fixed-length encoder, text outperforms image in 7 out of 16 groups (i.e., four tasks $\times$ four LoC groups) and shows no significant difference in the other 9, while on Qwen3.8-27B with the variable-length encoder, no significant difference is observed between image and text input.
\end{framed}

\subsection{RQ3 (Cost-effectiveness): How cost-effective is image input relative to text input across encoder type and input size?}\label{sec:results-c}

\begin{figure}
\centering
\includegraphics[width=\textwidth]{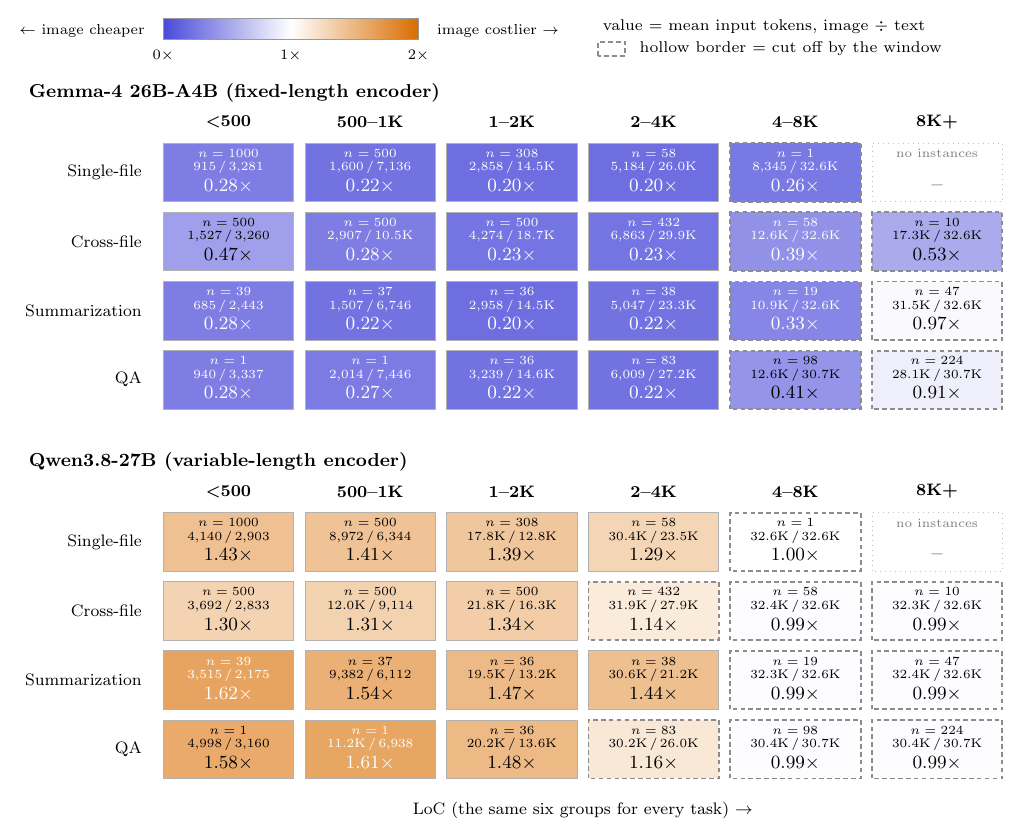}
\caption{The token cost and its ratio between the image input relative to the text input (mean input tokens per instance, image $\div$ text) for each task, model, and LoC group. Each cell prints the group size, the mean tokens of both modalities, their ratio, and a hollow border flags groups cut off by the window (at least one modality has a full-delivery rate below one half): where only text overflows, the ratio understates the per-LoC saving of images; where both overflow, it drifts to 1 by construction. A dotted square means no instances in that group.}
\Description{The token cost of the image input relative to the text input (mean input tokens per instance, image $\div$ text) for each task, model, and LoC group, on the layout of Fig.~\ref{fig:map} (top: Gemma-4; bottom: Qwen3.8); each cell prints the group size, the mean tokens of both modalities, and their ratio, and a hollow border flags groups cut off by the window (at least one modality has a full-delivery rate below one half).}
\label{fig:tokens}
\end{figure}

Fig.~\ref{fig:tokens} compares the token cost of text and image modalities, along with their ratio, across each task, model, and LoC group.
This cost difference is exactly what drives the feasibility gap of RQ1: Gemma-4's images average only 2.3 tokens per LoC against roughly 9--11 tokens for text, letting an image fit about 4$\times$ the LoC of text within the same window. While Qwen3.8's images average 13.6 tokens per LoC (above text's 9--11), which is why its image input overflows earlier than text.
We observe that the two models again diverge due to the different numbers of tokens their encoders produce per image.
For Gemma-4, image inputs consume only 0.23 to 0.64 times the tokens of text inputs when reading the same instances (specifically, 0.23$\times$ and 0.26$\times$ in the two completion tasks, 0.53$\times$ in the summarization task, and 0.64$\times$ in the QA task).
Within the range of LoC that text can still accommodate, this cost saving grows further as the LoC increases: dropping from 0.3--0.5$\times$ for the shortest inputs down to approximately 0.2$\times$ at 1,000 to 2,000 LoC.
This occurs because an image consumes a fixed number of tokens regardless of whether it contains 10 lines or over 100 lines of code (Fig.~\ref{fig:tokens}). In the region where only images fit (the 4--8K and 8K+ LoC groups of Fig.~\ref{fig:tokens}), the measured ratio climbs back from 0.26--0.41 in the 4--8K group to 0.53--0.97 in the 8K+ group. This is because the text input is already capped at the window, so the image input benefits from its larger effective context rather than a lower token count; where neither modality fits (beyond about 16,000 LoC, Fig.~\ref{fig:feasibility}), the ratio drifts to 1 by construction.
In contrast, Qwen3.8's image input costs 1.1–1.6 times as many tokens as text input. More specifically, 1.29 to 1.62 times as many tokens as text input in every LoC group not cut off by the window, and still 1.14--1.16 times in the two groups where its image input is already cut off (Fig.~\ref{fig:tokens}), failing to achieve any cost savings in any task.
Note that in the longest groups the text modality could take only part of the input, so its token count is capped at the window size, causing the ratio to underestimate the extent of Gemma-4's image savings per LoC (as indicated by the hollow borders in Fig.~\ref{fig:tokens}). The token difference is statistically significant in all 40 LoC groups of Table~\ref{tab:tasks} with more than one instance.

\begin{figure}
\centering
\includegraphics[width=\textwidth]{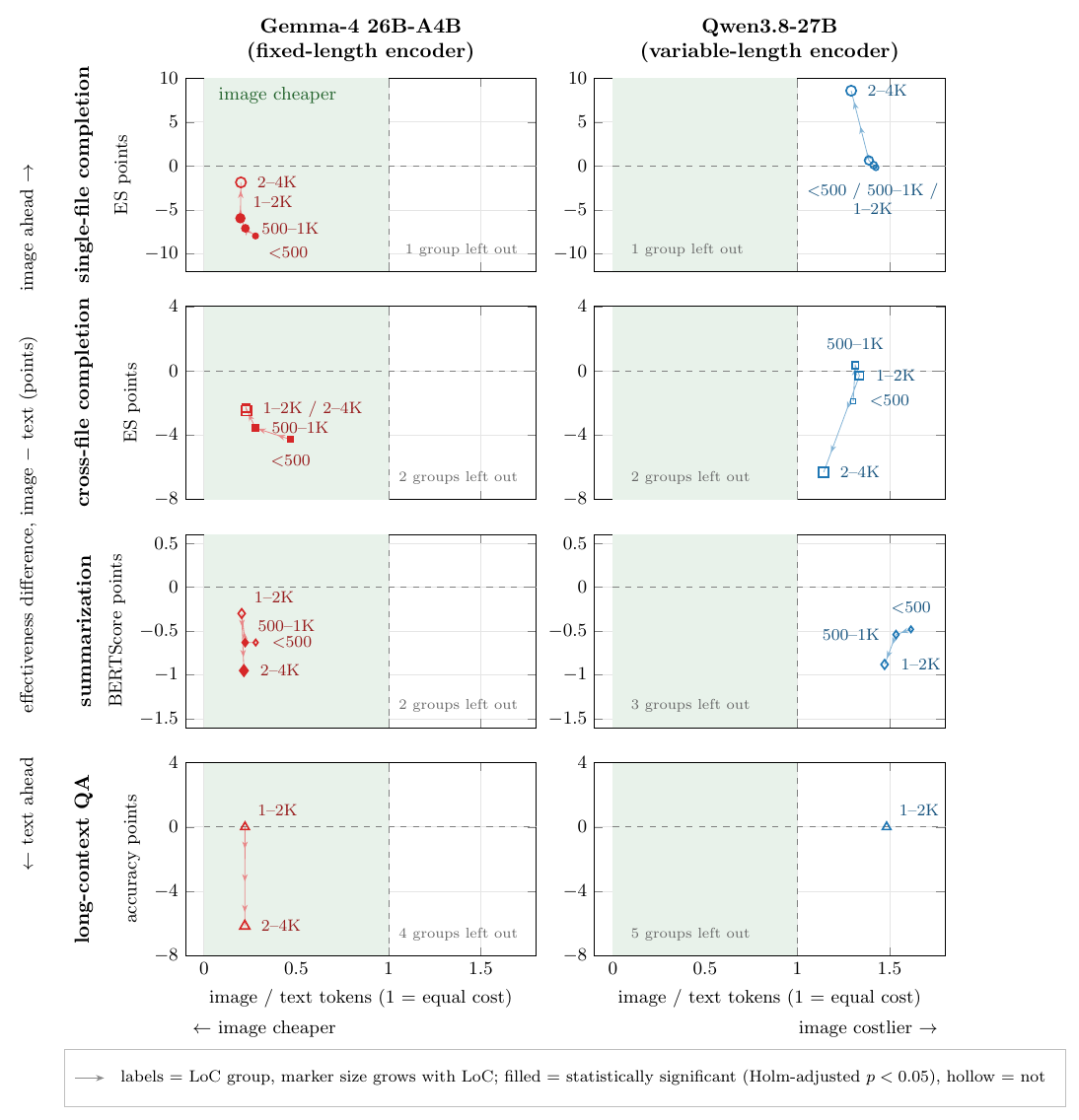}
\caption{Cost and effectiveness together, one panel per task (rows) and model (columns). Horizontal: the image/text cost ratio (1 = equal cost). Vertical: the paired effectiveness difference (image $-$ text) in points (edit similarity, BERTScore, or accuracy). Markers grow with LoC and the arrow follows increasing LoC; the marker shape only tells the task rows apart (circle, square, diamond, and triangle from top to bottom). Filled markers indicate statistically significant differences (Holm-adjusted p $<$ 0.05) and hollow markers are not. The shaded region is the cheaper side (ratio below 1), so a hollow marker inside it is cheaper and not significantly worse. Groups with fewer than 30 instances delivered in full in both modalities are left out.}
\Description{Cost and effectiveness together, one panel per task (rows) and model (columns).}
\label{fig:quadrant}
\end{figure}

Fig.~\ref{fig:quadrant} presents the cost-effectiveness of two modalities across models and tasks. Seven of the eight Qwen3.8 completion groups sit at 29--43\% higher token cost (per-group ratios of 1.29--1.43), and the eighth, cross-file 2--4K LoC, at 14\% (1.14). The results indicate that with the variable-length encoder, using text as the input is the better choice, as it usually achieves better performance while being cheaper.
Gemma-4's completion groups sit inside the cheaper region but below the zero line of performance, with the cost of losing 2 to 8 ES points but with only one-quarter of the tokens, as illustrated in Findings 1 and 2.

For the two long-document tasks where Gemma-4 has an effective-context advantage, the cost savings of tokens still persist (0.53$\times$ and 0.64$\times$, respectively), but the effectiveness difference remains under 1 point on summarization and, on QA, is not significant in the two groups with pairs (1--2K and 2--4K LoC) and not testable beyond, meaning this cost saving is reflected in effective context rather than a quantifiable increase in effectiveness.

\begin{framed}
\noindent\textbf{Finding 3:} For the variable-length encoder (Qwen3.8), text input is the better choice: image input yields no statistically significant improvement in effectiveness, consumes 1.1–1.6$\times$ as many tokens as text, and overflows the context window earlier. For the fixed-length encoder (Gemma-4), image input is the modality of choice for cost and effective context, requiring only 0.23–0.64$\times$ the tokens of text and providing the only way to exceed the 3,000–4,000 LoC threshold, though it never outperforms text in effectiveness.
\end{framed}

\subsection{RQ4 (Rendering): Does rendering configuration affect the effectiveness of image input?}\label{sec:results-d}

\begin{figure}
\centering
\includegraphics[width=\textwidth]{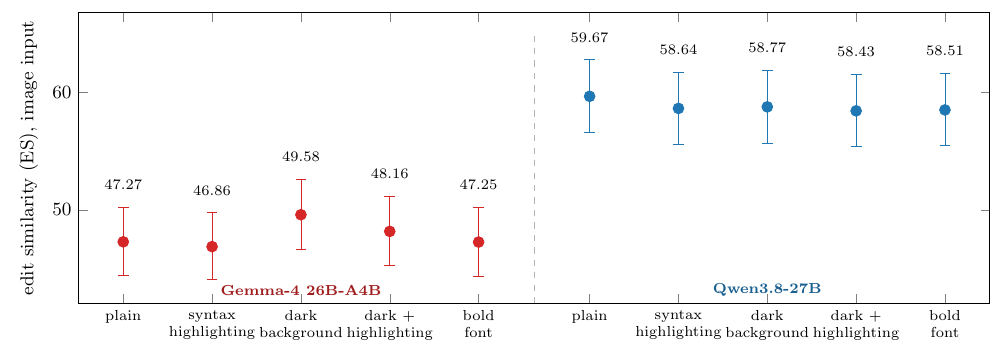}
\caption{The rendering ablation on 500 single-file completion instances below 1K LoC (image-input means with 95\% intervals, 500 instances per model): the plain rendering at the calibrated layout and four variants (syntax highlighting, a dark background, a dark background with syntax highlighting, and a bold font). No variant differs statistically significantly from the plain rendering after Holm adjustment.}
\Description{The rendering ablation on 500 single-file completion instances below 1K LoC (image-input means with 95\% intervals, 500 instances per model): the plain rendering at the calibrated layout and four variants (syntax highlighting, a dark background, a dark background with syntax highlighting, and a bold font).}
\label{fig:supplements}
\end{figure}

Fig.~\ref{fig:supplements} shows the image-input scores under the five renderings on the 500 single-file completion instances below 1K LoC.
None of the four variants differs statistically significantly from the plain rendering on either model after Holm adjustment, and all differences are at most 2.3 ES points.
The largest is the dark background on Gemma-4 (+2.30 points; unadjusted p = 0.023, Holm-adjusted p = 0.092); on Qwen3.8, the four variants score 0.9 to 1.2 points below the plain rendering (Holm-adjusted p = 0.079 each).
Under no rendering does image input overtake text input: it stays 2.2 to 4.9 points below the text input on Gemma-4 and 1.6 to 2.8 points below on Qwen3.8.

\begin{framed}
\noindent\textbf{Finding 4:} For the completion instances we re-rendered, syntax highlighting, a dark background, and a bold font have no statistically significant effect on the image-input score (at most 2.3 points), and under no rendering does image input overtake text input.
\end{framed}

\section{Discussion}\label{sec:discussion}

In this section, we explore the implications of our research findings for practitioners and researchers, as well as the threats to the validity of this study.

\subsection{Implications of Our Findings}\label{sec:discussion-a}

\textbf{We recommend that practitioners use text as long as the input fits the model's context window as text.} Across all of our comparison groups, image input never outperforms text (Finding 2). Furthermore, with variable-length encoders, images consume 1.1--1.6 times as many tokens as text (Finding 3). While taking screenshots does offer convenience in practice, using a fixed-length encoder incurs a loss of 2--8 ES points for code completion tasks (statistically significant in 5 of 8 groups, Holm-adjusted p $\leq$ 0.016). Meanwhile, using a variable-length encoder essentially wastes tokens: it shows no statistically significant effectiveness difference but costs more tokens (and hence more computation), and overflows earlier (Findings 1--3). Practitioners should not expect images to carry additional information that is not already contained in the corresponding text. Finally, the rendering theme, syntax highlighting, and font weight do not affect the result significantly, and the image input does not outperform text input (Finding 4).

\textbf{We recommend that practitioners render the input as images only when the input exceeds the context window as text and the model employs a fixed-length encoder.} For Gemma-4, image input consumes only about one-quarter of the tokens per LoC compared to text input, thereby giving an approximately 4$\times$ larger effective context at any window size.
Within our 32K-token window configuration, using images is the only effective method to deliver inputs exceeding 3,000--4,000 LoC to the model, reaching up to approximately 12,000 LoC in all cases (Finding 1). The trade-off, however, is a small but statistically significant decline in completion effectiveness (a drop of 2--8 points within our measurable range). On the long-document tasks where such inputs occur, the score gap between the two modalities is under 1 point on summarization and not testable on QA beyond 4,000 LoC, making this an effective-context advantage rather than an effectiveness advantage. Practitioners should not expect that allowing the model to see the entire codebase will result in better answers in these benchmarks.

\textbf{Practitioners should check how a model's encoder processes an image before switching input modality, and researchers should report it as a key variable.} Our two models sit on opposite sides of their own text input on every dimension except effectiveness (Findings 1 and 3): the same rendering that extends Gemma-4's effective context about 4$\times$ shrinks Qwen3.8's below that of text input. Whether image input is beneficial cannot be answered by the properties of the image; instead, it can only be answered via how the number of visual tokens scales with the image.
Therefore, we recommend that practitioners perform an empirical measurement with a single image of code before adopting either modality, and we encourage future research on ``code-as-image'' to report the measured token cost alongside every result.

\textbf{We encourage researchers to compare within one model by delivering the whole input without truncation, grouping instances by LoC, and reporting the token cost per LoC.} Our results diverge from the ``image wins'' claims of prior studies not because the models read images worse, but because the comparison is fair: we compare the image input to the \emph{same} model reading the \emph{same} input in full with a matched prompt.
The results show that in the two long-document tasks we study, the differences between the two input modalities stay under one point on summarization and are largely not testable on QA, where only a few instances are delivered in full in both modalities.

\subsection{Calibration of the Character Height}\label{sec:discussion-c}

This section details the calibration process outlined in Section~\ref{sec:design-d}, describing how the character height read by each model was measured, how the page layouts in Table~\ref{tab:models} were derived, and the two sets of control experiments.

Both models read pages rendered at a 16 px font (Table~\ref{tab:models}). After each encoder's own resizing, the characters are 7.9 px tall on Gemma-4 (5th percentile across pages; its encoder downscales each page to a fixed working resolution) and 15.7 px on Qwen3.8 (5th percentile), which processes the page near its native size. Both heights are above the lower legibility bounds we measured for each model (6.3 px and 12.5 px, respectively), which were determined as follows.

Prior to the main study, we ran each model to transcribe 50 images of real code rendered at a series of character heights, in order to determine its threshold height (the minimum character height at which transcription accuracy reaches 95\% of its plateau). The lower bound was set at 1.25 times the threshold height, with a safety margin to ensure every input page remains above the height where accuracy begins to fall. For Qwen3.8, the accuracy rose from 0.16 at 5 px to a plateau of 0.91 at 20 px. Its threshold height was determined to be 10 px, yielding a lower bound of 12.5 px. Gemma-4's accuracy was flat between 5 px and its 14.5 px effective maximum (0.82--0.84; its encoder downsamples every image), so we extended the height series down to 2 px, where its accuracy collapsed (0.76 at 3.5 px, 0.43 at 2.5 px, and 0.29 at 2 px). This established its threshold height at 5 px and its lower bound at 6.3 px. We then chose each model's page size so that every rendered line stays above its lower bound.

Two sets of control experiments ensured the reliability of this calibration. \textbf{First control.} We evaluated RapidOCR, a traditional optical character recognition engine, on the same image series. It reached its threshold height only at about 14 px on both series, far above the two models' threshold heights, confirming that the height series indeed spanned the legible range. \textbf{Second control.} We repeated the series on 17 of the 50 pages using code-obfuscated images, in which every identifier-like token composed of three or more characters was consistently renamed to a same-length consonant--vowel pseudo-word preserving case, so that a model could not ``read'' by reciting memorized public code. Gemma-4's transcription of obfuscated images closely matched the originals (original vs. obfuscated: 0.83 vs. 0.83 at native size; 0.82 vs. 0.78 at 5 px), whereas Qwen3.8 lost 0.03 at native size, 0.07 at its 10 px threshold height, and 0.17 at 6.9 px, indicating that its reading of small text partially relies on familiarity with public code. Since our benchmarks use public code, this favors Qwen3.8's image input processing for familiar code, but represents a potential threat for unfamiliar code (Section~\ref{sec:discussion-b}).

\subsection{Threats to Validity}\label{sec:discussion-b}

\textbf{Internal validity.} Threats to internal validity originate from experimenter bias and errors.
The phrasing of prompts could inherently bias the results toward a specific modality. To address this, we utilized uniform prompts for each task, with the two variants sharing the same task instruction and output constraints and differing only in the wording that points the model to the code (verified on the served prompts); the QA prompts use the benchmark's own instruction, changed only to point to the images (Section~\ref{sec:design-d}).
The rendering configuration could also artificially shift the performance of image inputs.
We therefore calibrated image geometry for each model using a transcription test over a series of character heights combined with OCR benchmarks and an obfuscated-identifier control. RQ4 shows that syntax highlighting, a dark background, and a bold font have no statistically significant effect, without letting image input overtake text input.
Model outputs wrapped in Markdown fences would be penalized as incorrect code; we therefore stripped these fences prior to scoring (0.2\% of completions contained them), and the unstripped raw scores led to identical conclusions. Each configuration was run once with greedy decoding; we therefore report sampling uncertainty over instances, not decoding variability. One completion group (Qwen3.8, cross-file 2--4K LoC) has only 71 pairs delivered in full in both modalities, so a difference below 7.7 points would not have been detected; we therefore do not read its non-significant result as evidence that the two modalities score alike.
Our division of instances into LoC groups is a choice. To validate this choice, we introduced a post-hoc check and re-partitioned the same instances under five alternative schemes (i.e., the four sampling groups per task, window-fraction, quartile, and two sets of jittered boundaries). The results show that all core conclusions remain robust: under no scheme does any group show a statistically significant advantage for the image input (Wilcoxon signed-rank test, Holm-adjusted within each scheme).

\textbf{External validity.} Potential threats to external validity primarily relate to the generalizability of our findings.
We studied two models, which were selected because they represent two extremes of encoder types, and the direction of all feasibility and cost results is dictated by this difference; however, the size of the effectiveness gap is model-specific, so we encourage future research to add encoders of both kinds. The benchmarks we built upon are inherently Python-based: all four tasks use Python, and rendered code in other programming languages might read differently. Nonetheless, the encoder dynamics driving Findings 1 and 3 are independent of the programming language, and we encourage future work to extend this study to other languages. The context window was set to 32K tokens for both modalities. Longer context windows, retrieval techniques, or text compression could produce more relevant data for investigation, and this study does not benchmark against those techniques. The image input is rendered as plain, undecorated images. In contrast, real-world editor screenshots feature syntax highlighting, line numbers, and diagnostic overlays, which RQ4 only preliminarily addresses, and future research should extend these rendering ablations to decorated screenshots.

\textbf{Construct validity.} Threats to construct validity center on whether our evaluation metrics truly capture what they claim to assess. Edit similarity, BERTScore, and multiple-choice accuracy are the native metrics adopted by the benchmarks. However, two of the tasks turned out to offer little measurement headroom. On summarization, the maximum output length of 128 tokens (Table~\ref{tab:tasks}), which is below the benchmark's own default of 512, is reached by 99\% of Gemma-4's and 95\% of Qwen3.8's summaries in both modalities, whereas the reference documentation has a median length of about 1,500 tokens; BERTScore therefore compares the opening of each summary with the full reference, and even the reference's own first 128 tokens score only 91, which bounds the scale on which both modalities score 81--82. The truncation is identical for the two modalities, and neither the scores nor the image $-$ text difference correlates with the reference length (Spearman $|\rho|$ $\leq$ 0.10), so it does not favor either modality; however, differences that would appear later in a full-length summary cannot surface under this limit. LongCodeQA leaves at most two groups per model testable, so its accuracy differences cannot be attributed to either modality. We treat both as characteristics of the benchmark setup rather than a feature of either modality.
Our transcription calibration revealed that Qwen3.8 performed worse when reading obfuscated pages than when reading original pages, by 0.03 at native size and 0.07 at its threshold height (Section~\ref{sec:discussion-c}), indicating that a portion of its reading proficiency relies on familiarity with public code. Since our benchmarks are public code, this favors Qwen3.8's image input (on which its absence of significant differences is based), and the result may not transfer to unfamiliar code. In the QA task, text and image inputs also differ in instruction following, not just modality (Section~\ref{sec:results-b}): Qwen3.8 answers with a bare letter in the text input and with prose in roughly half of the image-input instances, whereas Gemma-4 exhibits the exact opposite behavior, so part of every QA gap is format compliance rather than reading.

\section{Conclusion}\label{sec:conclusion}

In this paper, we compared image inputs against text inputs on the same vision-language model with full contexts, across four programming tasks and two models whose encoders process an image in opposite ways, with matched prompts, calibrated rendering, and paired significance tests with effect sizes.
Our results demonstrate that whether a model can still receive the entire input as images is decided by its encoder type: image inputs read by a fixed-length encoder cost about one-quarter of the tokens per LoC compared to text input, and give about 4$\times$ the effective context of text input within the same context window. In contrast, images read by a variable-length encoder cost more tokens than text and overflow at lower LoC. In addition, on instances delivered in full in both modalities, image inputs never outperform text inputs: on the variable-length encoder, the two modalities show no statistically significant difference in any of the 8 completion groups, while on the fixed-length encoder, image inputs fall statistically significantly below text inputs in 5 of 8 completion groups (Holm-adjusted p $\leq$ 0.016; by 6--8 points on the three shorter single-file groups and 3.6--4.3 points on the two shorter cross-file groups), with negligible effect sizes.
For a variable-length encoder, text input is never worse than image input and performs better in terms of token consumption and effective context, whereas for a fixed-length encoder, images are the preferred choice for cost and effective context, but never for effectiveness.
Finally, we observe that the rendering configuration barely matters: syntax highlighting, a dark background, and a bold font have no statistically significant effect on the image-input score, and image input still does not overtake text input.
These findings offer practitioners a simple rule (i.e., use text input whenever it fits, and image input only with a fixed-length encoder when text overflows) and offer researchers a fair-comparison protocol for future studies of code as images.

\bibliographystyle{ACM-Reference-Format}
\bibliography{references}

\end{document}